\documentclass[11pt]{article}
\usepackage[preprint]{acl}
\usepackage{times,latexsym}
\usepackage[T1]{fontenc}
\usepackage[utf8]{inputenc}
\usepackage{microtype,inconsolata,graphicx,booktabs,amsmath,amssymb,xcolor}
\newcommand{\memjev}{\textsc{MemJev}}
\hypersetup{pdftitle={Remembering What Still Holds: Deploying Versioned Memory for Advertiser Support},pdfauthor={Ming Xu, Yiding Sun, Linfang Shang, Lingxiang Hu, Ning Zheng, Wei Xu}}

\newcommand{\LoRag}{78.25}

\newcommand{\LoMem}{69.61}

\newcommand{\LoHy}{72.73}

\newcommand{\LoCore}{80.84}

\newcommand{\LoHeldCore}{80.52}

\newcommand{\LoHeldRag}{77.52}
\newcommand{\LoHeldMem}{69.72}
\newcommand{\LoHeldHy}{72.89}

\newcommand{\LmRag}{82.60}

\newcommand{\LmLc}{89.40}

\newcommand{\LmRzero}{81.80}

\newcommand{\LmCore}{88.20}

\title{Remembering What Still Holds:\\ Deploying Versioned Memory for Advertiser Support}
\author{Ming Xu\thanks{Corresponding author.}, Yiding Sun, Linfang Shang, Lingxiang Hu, Ning Zheng, Wei Xu \\
  Tencent \\
  \texttt{\{flemingxu,emanuelsun,faelynshang,lingxianghu,yodazheng,davidxu\}@tencent.com}}

\begin{document}
\maketitle
\begin{abstract}
Advertisers sometimes refer to a campaign by an account they no longer use. Our support assistant needs the old account ID to find the campaign, but recommending that account would be a mistake. We deployed a long-term memory system that distinguishes additions from replacements at write time. It keeps superseded records searchable and links them to their successors, so a query mentioning an old ID can retrieve the current account and dated excerpts from the conversation. In a two-week A/B test, a service expert reviewed replies for 200 returning accounts per arm. The share of reviewed replies that treated outdated information as current fell from 11.4\% to 2.3\%, while the share rated satisfactory rose from 64.2\% to 72.8\%. The new system processed updates in the background. Memory reads took 38\,ms at the median and 92\,ms at the 95th percentile.
\end{abstract}

\section{Introduction}
\label{sec:intro}
\begin{figure}[t]
\centering\includegraphics[width=\columnwidth]{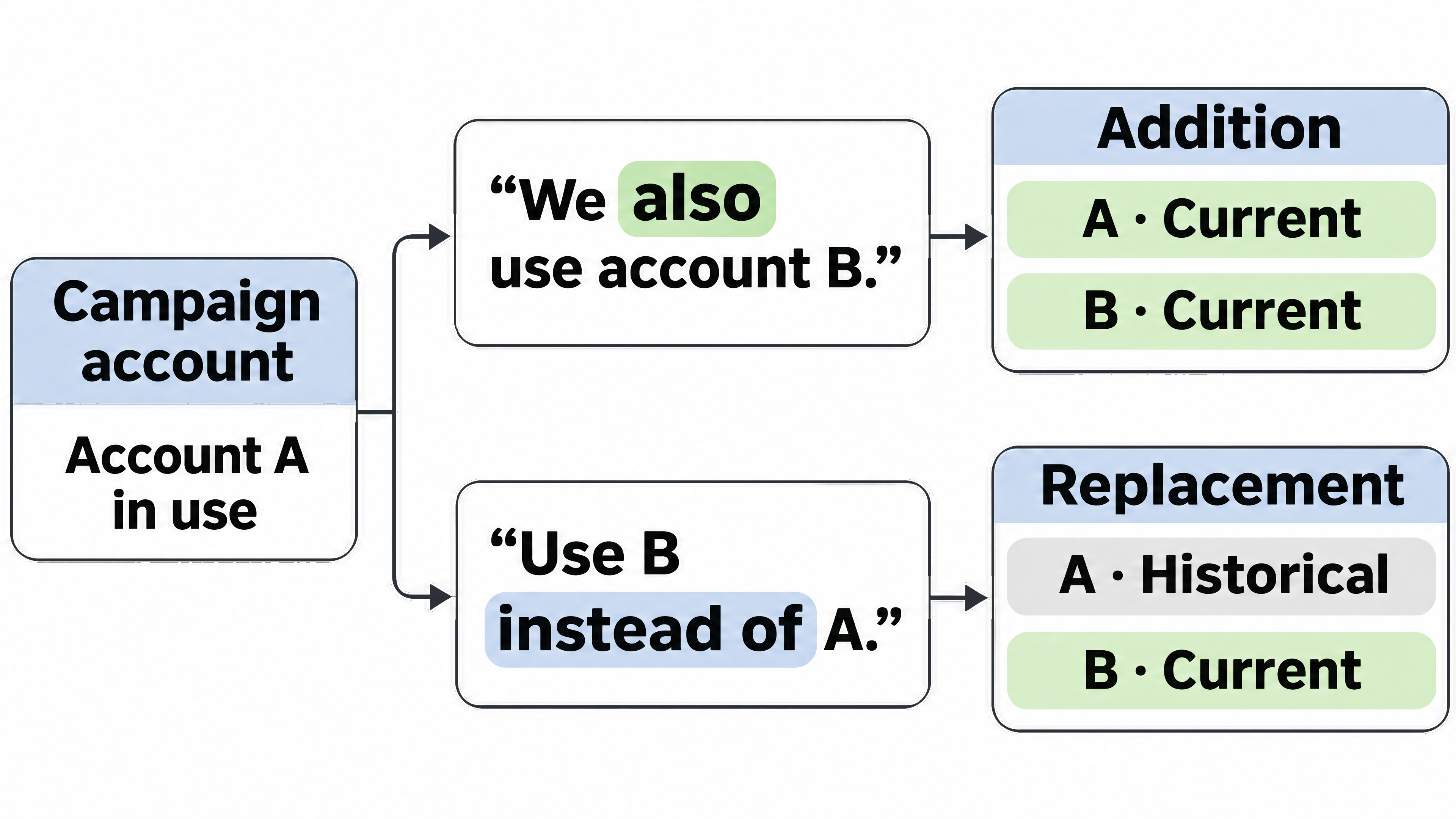}
\caption{Both updates introduce account B. Only the replacement makes A a historical record for this campaign.}
\label{fig:add_or_replace}
\end{figure}

``Which accounts are we using now for the campaign we started on A?'' The answer depends on what the advertiser told the support assistant a few days earlier. ``We also use account B'' means that both A and B are still in use. ``Use B instead of A'' leaves only B (Figure~\ref{fig:add_or_replace}). The question itself names the same account in both cases.

Our previous support assistant extracted facts from each exchange and appended them to later requests. Even with both account IDs in the prompt, the language model had to reconstruct the advertiser's decision each time the campaign came up. Keeping only the newest account would lose A in the first case. Deleting A after a switch would discard the very clue the advertiser used to identify the campaign.

We moved the decision to the point where the assistant writes to long-term memory (Section~\ref{sec:method}). A background process extracts claims from the conversation. When a claim resembles a stored fact, our decision model, \memjev{}, selects the record to update or declines to link the two. For a replacement, the writer marks the old record as historical and links it to its successor. It checks message timestamps so that a delayed update cannot overwrite a newer decision. A search for A can now lead the assistant to B, while dated excerpts preserve what the advertiser originally said. For live information, such as the review status of an ad, the assistant queries a business tool.

Writing in the background kept this work off the response path. Reading memory still had a hard deadline: after 500\,ms, the assistant answered without it. For accounts with more than 5,000 stored facts, lexical search initially took 700\,ms. The customers with the longest histories could therefore get replies that ignored those histories entirely. Rebuilding the search index only when the underlying records changed brought lookup time for these accounts down to 170\,ms (Section~\ref{sec:deployment}).

The two-week A/B test compared the complete memory systems. Among replies reviewed for returning advertisers, 2.3\% used outdated facts with the new system, compared with 11.4\% under the previous one. We also evaluated answers offline (Section~\ref{sec:offline}) and isolated the effect of versioning on retrieval by replaying 106 changes to previously stored facts (Section~\ref{sec:diagnostics}). When we searched for the old fact, append-only storage returned it as current in all 106 cases. With versioning, it still surfaced as current in seven.

\section{Related Work}
\paragraph{What to store.} Full history preserves the source but can make relevant evidence hard to locate \citep{liu2023lost_in_the_middle}. Raw-turn retrieval selects passages at query time \citep{lewis2020rag}. MemGPT manages context tiers \citep{packer2023memgpt}; MemoryBank summarizes past interactions and forgets or reinforces them over time \citep{zhong2024memorybank}. Mem0 extracts conversational facts and consolidates them on later turns \citep{chhikara2025mem0}. MemOS treats memory as an operating-system layer with an explicit lifecycle \citep{li2025memos}. DPCM, which we evaluate as Hy-Memory, links a superseded fact to its predecessor and runs an offline pass that induces schemas over a graph \citep{fei2026dcpm}. Our design retrieves both explicit current facts and dated excerpts, preserving details that a fact extractor may omit.

\paragraph{When a fact is valid.} Zep stores temporal validity on a knowledge graph \citep{rasmussen2025zep}. TOKI resolves contradictions with bitemporal write operators and keeps the losing fact in an audit row \citep{wang2026toki}. TEPA revokes the active memory when newer evidence conflicts under the same key \citep{zhou2026tepa}, and MoM commits one current value at write time while retaining the entry it displaces \citep{qin2026mom}. TEM keeps versioned facts and labels historical versions for the reader \citep{song2026tem}. STALE and StateMem test whether a system can tell that a stored fact no longer holds \citep{chao2026stale,fan2026statemem}. Supersede shows that a stronger reader does not close this update gap \citep{patel2026supersede}. LEDGER decides the current value by explicit rules and keeps the period each value held \citep{islam2026ledger}. These studies are offline. We operate version links and an event-time guard in a customer-facing agent, with a bounded prompt, live business tools and production latency.

\paragraph{Structured decisions and industrial QA.} System-One models such as Jev return typed, calibrated decisions over supplied options instead of free text \citep{typesafe2026jev}. \memjev{} applies this interface to memory updates with a self-hosted model; we release its training and serving code as train-jev \citep{xu2026trainjev}. On the same advertising platform, \citet{li2026faithful} deploy faithful retrieval-augmented QA over a shared knowledge base. We address the complementary problem of per-account conversational memory.

\section{Write-Time Versioning}
\label{sec:method}
\begin{figure*}[t]
\centering\includegraphics[width=\textwidth]{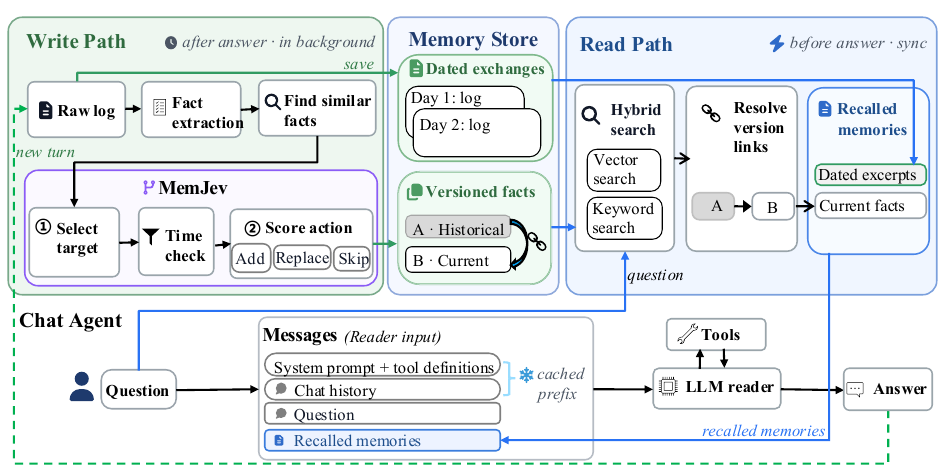}
\caption{The LLM reader produces the answer, calling tools when live values are needed. The new exchange enters the asynchronous write path. The figure shows MemJev's matched-target path; recalled memories combine current facts and dated excerpts.}
\label{fig:architecture}
\end{figure*}

\subsection{From a turn to a version change}
After the answer is sent, the asynchronous writer saves the exchange to the raw log and passes it to a \texttt{Qwen3.8-27B} extractor (Figure~\ref{fig:architecture}). The extractor proposes short claims with their speaker, source and available time information. We retain concrete statements from both sides: ``try raising the bid'' is advice, whereas ``we raised the bid'' is a reported action. The decision model sees the extracted claims and candidate records rather than the raw exchange. The extractor must therefore preserve information that determines the relation, such as whether a choice supplements or replaces an earlier one.

\paragraph{Finding similar facts.} For a new claim $c$, we retrieve up to five similar current facts within the account using \texttt{bge-m3}. Up to three earlier versions of each fact provide context, and related proposals from the same write batch may also be candidates. If no candidate meets the cosine threshold of 0.60, the writer appends the new claim without a classifier call. This shortcut handles 41.2\% of production writes at no decision cost.

\paragraph{Two-stage decision.} \memjev{} (\emph{Memory Jev}) is our self-hosted System-One decision model for memory writes. Like TypeSafe's Jev \citep{typesafe2026jev}, it answers closed-set questions with calibrated probabilities instead of generating text, so every output is a valid record ID or action. It first selects a target record or \texttt{NONE}. When a target exists, a time check restricts the action set, and \memjev{} then scores the remaining actions. A replacement retires the earlier record and links it to its successor. Supplements preserve both facts; conflicts preserve incompatible evidence for the reader. Duplicates are skipped.

In the opening example, the extractor retains whether the advertiser added B or chose it instead of A. For a replacement, the writer links B to the campaign's current account record: the active record becomes B and the history retains A. For an addition, both accounts stay current.

\paragraph{Event-time guard.} Let $h$ be the selected current row, $t(c)$ the source time of the new claim, and $t(h)$ the stored time. If $t(c)<t(h)$, the writer excludes replacement, negation and deletion of $h$, so a late-arriving older report is stored as history instead of overwriting a newer value. The check runs \emph{after} target selection and \emph{before} action scoring, and accepted changes are committed under an account lock.

\paragraph{Decision model.} \memjev{} adds LoRA and a 24-slot classification head to the open \texttt{Qwen3.8-27B} model, distilled on 655,806 domain-agnostic examples and refined on gold and rule-derived labels; training uses no internal service logs. Training and serving code for this model is released as train-jev \citep{xu2026trainjev}. Proposals are batched within each stage, and the decision stage takes 42\,ms at the median (Appendix~\ref{app:impl}).

\subsection{Retrieving current facts and past evidence}
The read path combines dense matching with lexical retrieval. An exact creative ID or product name is useful lexical evidence; a phrase such as ``the account we stopped using'' need not resemble the wording of the current record. When a retired row scores highly, its replacement can inherit that score:
\[
 s(h_{\rm current}) \leftarrow \max\{s(h_{\rm current}), s(h_{\rm retired})\}.
\]
This lets a mention of the former account retrieve the decision that replaced it, while the older version stays historical evidence rather than re-entering the current record.

Alongside the current facts, we add up to five deduplicated, dated raw excerpts. An extracted fact can preserve the conclusion of a five-step instruction while losing the steps; the excerpt recovers them. In the deployed service, a compact entity catalog is also available; offline replays disable it to compare memory representations alone.

The LLM reader receives system instructions, tool definitions and chat history before the question and recalled memories, so prefix caching reuses the unchanged part of each request. When a request asks for a live value, the reader calls a business tool; for example, the review tool takes an account ID and a creative ID and returns the latest status for that creative.

\section{Deployment and Online Evaluation}
\label{sec:deployment}
The production assistant is built on our open-source Agentica SDK \citep{xu2026agentica}. Both arms share the agent, the \texttt{Qwen3.8-27B} reader, prompts and business tools, and differ only in the memory layer.

\subsection{Online A/B test}
We ran a two-week online A/B test on production traffic. A fixed salted hash of the account ID assigned 10\% of accounts to the treatment arm and the rest to the previous production memory; assignment was sticky and memory was account-scoped. As the comparison arm we drew an equally sized random sample of baseline accounts, also 10\% of accounts, so the two arms are matched 1:1; the remaining baseline accounts were excluded from the comparison. The baseline was the previous production memory: after each turn, an LLM extracted memories from the conversation, and the stored memories were appended to the next request without version resolution. The treatment arm used the full system in Figure~\ref{fig:architecture}: versioned records, current facts with dated excerpts, and the production entity catalog.

We defined returning accounts as those active on at least two days during the test. This left 1,240 baseline accounts (4,620 sessions) and 1,218 treatment accounts (4,540 sessions) eligible for expert review. We computed behavioral metrics over all replies in the two comparison arms before the return-visit filter.

\begin{table}[t]
\centering\small\setlength{\tabcolsep}{2.5pt}
\begin{tabular}{@{}lrrrr@{}}\toprule
Metric & Base & Ours & $\Delta$ pp & Rel.\\\midrule
Satisfactory reply $\uparrow$ & 64.2 & \textbf{72.8} & $+8.6$ & $+13.4$\\
Memory complaint$^*$ $\downarrow$ & 8.9 & \textbf{4.2} & $-4.7$ & $-52.8$\\
Repeated question $\downarrow$ & 14.8 & \textbf{6.1} & $-8.7$ & $-58.8$\\
Outdated fact used $\downarrow$ & 11.4 & \textbf{2.3} & $-9.1$ & $-79.8$\\\midrule
Human handoff $\downarrow$ & 13.1 & \textbf{11.9} & $-1.2$ & $-9.2$\\
Like rate $\uparrow$ & 0.28 & \textbf{0.30} & $+0.02$ & $+7.1$\\
Dislike rate $\downarrow$ & 0.14 & \textbf{0.11} & $-0.03$ & $-21.4$\\
\bottomrule
\end{tabular}
\caption{Two-week A/B test. Top: separate labels (\%) on reviewed replies from 200 returning accounts per arm. Bottom: rates (\%) across all replies in each comparison arm. Rel. is relative change (\%). $^*$Complaint or escalation attributed to memory.}\label{tab:online_results}
\end{table}

\paragraph{Review protocol.} We sampled 200 returning accounts per arm. A service expert reviewed model pre-labels in conversation order without seeing arm assignments. We report rates over reviewed replies. A satisfactory reply resolves the request given the account history. A repeated question asks for information already supplied; an outdated reply treats a superseded fact as current. Memory complaints include escalations attributed to memory.

\paragraph{Results.} The share of satisfactory replies was 8.6 percentage points higher with the new system (Table~\ref{tab:online_results}). The assistant asked customers to repeat information in 6.1\% of reviewed replies, down from 14.8\%. Across the comparison arms, the share of replies followed by a human handoff was 11.9\% with the new system and 13.1\% with the baseline.

\subsection{Serving at production scale}
\paragraph{Latency.} Memory reads are synchronous: every request reads memory before the reader is called, with a 500\,ms timeout after which the turn proceeds without memory. The read takes 38\,ms at the median and 92\,ms at P95 (Table~\ref{tab:serving}). Writes are asynchronous: a background job batches every five question--answer turns of an account into one write, with a 10\,s timeout. No read or write timed out during the two-week test, and the treatment arm's first-token latency (3.2\,s) stayed on par with the baseline's (3.1\,s).

\begin{table}[t]
\centering\small\setlength{\tabcolsep}{5pt}
\begin{tabular}{@{}lrr@{}}\toprule
Stage & Median & P95\\\midrule
Memory read & 38\,ms & 92\,ms\\
Batched write (async) & 1.42\,s & 3.18\,s\\\bottomrule
\end{tabular}
\caption{Production memory latency. Reads precede the answer; writes run in the background after the answer is sent.}\label{tab:serving}
\end{table}

\paragraph{Cost.} The extractor, \memjev{} and the reader all build on the open \texttt{Qwen3.8-27B} model; they are self-hosted and served with vLLM on 2$\times$ NVIDIA H20 GPUs per replica, the same serving setup as our production advertising QA system \citep{li2026faithful}. The similarity shortcut skips the decision model for 41.2\% of writes, and \memjev{} scores the rest in 42\,ms at the median. Placing the changing memory block after the system prompt, tool definitions and chat history yields an input-token cache hit rate of 88.9\% across traffic.

\paragraph{Retries and timeouts.} When long exchanges exceeded the extractor's output budget, we split them at a user turn and retried before committing. We keyed writes by source message to avoid duplicates. The index fix in Section~\ref{sec:intro} affected fewer than 3\% of customers. Table~\ref{tab:serving} reports latency after the fix; the 99th percentile for reads was 165\,ms.

\section{Offline and Diagnostic Evaluation}
\label{sec:offline}
\subsection{Ad-MemBench}
\paragraph{Benchmark.} We built Ad-MemBench from de-identified support logs for 279 advertiser accounts. Its 540 cross-day test cases pair a question with a conversation history that establishes the facts needed to answer it. In 217 cases, a later statement supersedes an earlier value. An answer is \emph{stale} if it presents that value as current.

\paragraph{Setup.} We replayed each history in order with the same non-thinking \texttt{Qwen3.8-27B} reader, prompt and same-day context, without business tools or the entity catalog. We varied the historical evidence, testing two retrieval budgets each for recent history, raw-turn RAG and Mem0 \citep{chhikara2025mem0}. A service expert reviewed model pre-labels for completeness (all essential facts correct, no material omission) and staleness (Appendix~\ref{app:data}).

\begin{table}[t]
\centering\small\setlength{\tabcolsep}{3pt}
\begin{tabular}{@{}lrrr@{}}\toprule
Evidence & Tok. & Comp.$\uparrow$ & Stale$\downarrow$\\\midrule
\multicolumn{4}{@{}l}{\emph{Compact budget}}\\
Recent history (1.2k) & 980 & 65.00 & 19.35\\
Raw-turn RAG ($k=4$) & 1,112 & 72.78 & 21.20\\
Mem0 ($k=2$) & 122 & 76.11 & 10.14\\\midrule
\multicolumn{4}{@{}l}{\emph{Larger budget}}\\
Recent history (4k) & 2,680 & 89.63 & 0.92\\
Raw-turn RAG ($k=16$) & 2,855 & 90.56 & 1.38\\
Mem0 ($k=50$) & 570 & 79.26 & 3.69\\\midrule
Ours & 2,815 & \textbf{93.70} & \textbf{0.46}\\\bottomrule
\end{tabular}
\caption{Ad-MemBench expert ratings (\%) with the same 27B reader. Completeness uses 540 questions; Stale uses the 217 change questions. Tok. is median historical input tokens.}\label{tab:ad_membench}
\end{table}

\paragraph{Results.} The expert judged 506 of 540 answers complete (Table~\ref{tab:ad_membench}). At similar median token counts, our system answered 17 more questions completely than raw-turn RAG ($k=16$), a difference of 3.15 percentage points (account-level bootstrap 95\% CI: 1.30 to 5.16). There was one stale answer versus three on 217 change questions.

\paragraph{Public benchmarks.} With the same reader, accuracy was \LoCore\% on LoCoMo \citep{maharana2024evaluating}, \LmCore\% on all 500 LongMemEval-S questions \citep{wu2025longmemeval} and 51.24\% on PersonaMem-v2 \citep{jiang2025personamem}. Table~\ref{tab:public_full} compares systems on shared questions.

\section{What Does Versioning Change?}
\label{sec:diagnostics}
\subsection{Stored facts and generated answers}
\label{sec:write_policy}
We replayed 145 updates with the target already stored: 106 replacements or negations and 39 additions, as labeled by a reference model. We compared the recorded \memjev{} action with appending the same claim, then searched for the previous fact (Appendix~\ref{app:policy}).

\begin{table}[t]
\centering\small\setlength{\tabcolsep}{3pt}
\begin{tabular}{@{}lrrr@{}}\toprule
Outcome & $n$ & Versioned & Append\\\midrule
Only new fact current & 106 & 98 & 0\\
Old fact retrieved as current & 106 & 7 & 106\\\midrule
Both facts current & 39 & 24 & 39\\\bottomrule
\end{tabular}
\caption{Paired storage replay. Top: replacements and negations. Bottom: additions. The first two rows measure storage and retrieval separately.}\label{tab:write_policy}
\end{table}

Versioning left only the new fact current in 98 of 106 changes (Table~\ref{tab:write_policy}). In seven cases the old fact still surfaced as current; in one neither fact was current. For additions the preferred outcome reverses: both facts should survive. The writer kept both in 24 cases, skipped the new fact in ten and retired the old one in five.

\paragraph{Does the answer change?} We reran all 540 questions with the same reader and excerpt policy, varying only how the writer updated facts (Appendix~\ref{app:e2e_write}). An automatic grader marked 510 answers complete with versioning and 506 with append-only storage. It flagged stale answers on the same four of 217 change questions in both runs. The online comparison measures the full memory upgrade, not the effect of versioning alone.

\subsection{When the writer declines a link}
\label{sec:decisionaudit}
We gave \memjev{} and Jev 1.13.0 \citep{typesafe2026jev} identical options for 300 target selections and 300 action choices. A separate model chose references without seeing either system's output. Agreement was 85.83\% for \memjev{} and 81.17\% for Jev overall, and 88.79\% versus 77.57\% on the 107 state-changing actions.

When the reference specified no target, \memjev{} declined to link in 130 of 144 cases, versus 99 for Jev. When the reference specified a target, \memjev{} selected it less often (129 of 156 versus 145). A missed link can leave two conflicting values in view; a wrong link risks retiring an unrelated fact.

\subsection{Delayed updates and missing details}
\label{sec:write_audit}
For three successive values of one field, the writer stored and retrieved the latest value in all six arrival orders using message timestamps. With arrival timestamps it did so only in the two orders where the latest value arrived last (Appendix~\ref{app:policy}).

\label{sec:publicresults}
On LongMemEval-S, we compared two retrieval settings capped at 50 items. Accuracy was \LmRzero\% with facts alone and \LmCore\% when excerpts occupied some of those slots. The largest difference was on the 56 questions about earlier assistant turns: 19 answers changed from incorrect to correct and two went the other way.

\section{Conclusion}
An old account ID can still identify a campaign after the advertiser switches accounts. Version links let the assistant use that ID for search without presenting it as current. In production, 2.3\% of reviewed replies used outdated facts with the new memory system, compared with 11.4\% under the previous one. Changing only the write policy altered which facts appeared current, yet both policies produced stale answers on the same four replay questions. Evaluating a memory upgrade requires checking both the records retrieved and the answers customers receive.

\section*{Limitations}
The online comparison covers one Chinese-language service. We selected returning accounts after assignment, so the reviewed replies describe that cohort. Ad-MemBench measures performance on constructed scenarios without live tools or the entity catalog; its scores do not estimate accuracy on incoming requests. The write audit uses model-assigned references on a stratified sample.

\section*{Ethics Statement}
The service operated under the platform's privacy policy with enterprise authorization. We removed identifiers and reviewed the benchmark for sensitive information. We do not release customer conversations or annotations. Retired records, source messages and search indices remain subject to access and retention controls.

\bibliography{references}
\onecolumn
\appendix
\section{Implementation and Evaluation Details}
\label{app:impl}
\paragraph{Memory settings.} We extract claims at temperature zero and embed them with 1,024-dimensional \texttt{bge-m3}. The decision model uses rank-16 LoRA (scale 32) and a 24-slot head. We shuffle the candidates in 30\% of the teacher examples, refine the model on 37,147 gold and 12,947 rule-derived examples, and calibrate on 2,468 held-out examples. The 42\,ms median decision time excludes extraction and commit. Production reads combine dense retrieval and BM25+ ($k_1=1.5$, $b=0.75$) and return up to 20 facts and five dated excerpts.

\paragraph{Ad-MemBench.}\label{app:data}
The reader saw the question and conversation context, but not the reference facts. A service expert reviewed model pre-labels without seeing system names. After a switch from A to B, ``formerly A, now B'' is correct; reporting A as current is stale. Only the 217 change questions enter the stale rate. Completeness uses all 540 questions, including those with no change in state.

\paragraph{Paired comparisons.} We drew 279 accounts with replacement 20,000 times, keeping each account's questions paired across systems. We recomputed question-level rate differences in each draw and report the 2.5th and 97.5th percentiles. The intervals cover account sampling for the offline benchmark. Token counts are observed medians, not matched per-question limits. Mem0 used dense retrieval without its optional BM25 search; at $k=50$ it returned a median of nine records.

\paragraph{Write-policy replays.}\label{app:policy}
For the storage test, each store initially contained just the target. We fixed the extracted claim, embeddings and candidate routing. One writer replayed the recorded decision and confidence; the other appended without selecting a target. We checked record IDs and active flags, excluding excerpts and historical links from the results. For the separate timing test, we fixed extraction and target selection and varied only whether the writer received message or arrival timestamps.

\paragraph{Answer replay.}\label{app:e2e_write}
We generated fresh answers from the same history snapshots, sharing extracted claims, reader, retrieval limits and excerpt policy. Median history length was 2,830.5 tokens with versioning and 2,834.5 with append-only storage. DeepSeek-V4-Flash graded these new answers automatically, separately from the expert review in Table~\ref{tab:ad_membench}. The four differences in completeness all favored versioning and came from four accounts (two-sided exact sign test, $p=0.125$).

\paragraph{Public benchmarks.}\label{app:public}
We used Mem0 2.2.1 and Hy-Memory 2.0.4 (\texttt{ultra}). DeepSeek-V4-Flash graded LoCoMo and LongMemEval-S, with additional votes for disagreements or parsing failures and rule-based scoring for abstentions. The LoCoMo holdout excludes questions used to tune retrieval, not entire conversations. PersonaMem-v2 scores the selected option directly; the writer received no persona profiles.

\begin{table}[!htbp]\centering\small
\begin{tabular}{@{}lrrrr@{}}\toprule
 & \multicolumn{2}{c}{LoCoMo} & LongMemEval-S & PersonaMem-v2\\\cmidrule(lr){2-3}
System & All (1,540) & Held out (1,232) & Shared (100) & All (964)\\\midrule
Raw turns & \LoRag & \LoHeldRag & 83.00 & 47.30\\
Mem0 & \LoMem & \LoHeldMem & 69.00 & 49.90\\
Hy-Memory & \LoHy & \LoHeldHy & 73.00 & 45.44\\
Ours & \LoCore & \LoHeldCore & 89.00 & 51.24\\\bottomrule
\end{tabular}
\caption{Accuracy (\%). The four systems share a 100-question subset of LongMemEval-S. On all 500 questions, our system scored \LmCore\%, raw turns \LmRag\%, and full conversation history \LmLc\%.}\label{tab:public_full}
\end{table}

\end{document}